\documentclass[letterpaper,10pt,conference]{ieeeconf}
\IEEEoverridecommandlockouts
\usepackage[utf8]{inputenc}
\usepackage[T1]{fontenc}
\usepackage{graphicx}
\usepackage{amsmath}
\usepackage{amssymb}
\usepackage{booktabs}
\usepackage{algorithm}
\usepackage{algpseudocode}
\usepackage{cite}
\usepackage{url}
\usepackage{subcaption}
\usepackage{hyperref}

\newcommand{\systemname}{RAI}

\newcommand{\draftfigure}[3]{%
  \IfFileExists{#1}{\includegraphics[width=\linewidth]{#1}}{%
    \fbox{\parbox[c][#2][c]{0.93\linewidth}{\centering\small #3}}}}

\title{\LARGE \bf
Built for the Long Run: Sustained Mobile Manipulation under Incomplete Knowledge and Execution Uncertainty
}

\author{
Yizhi Zhou$^{1,2}$, Taimeng Fu$^{1,3}$, Charles Lambert$^{1}$,
Shuvam Mukherjee$^{1}$, Steven Kan$^{1}$,\\
Steven Flygare$^{1}$, Robert Ohgami$^{1}$, Jianfei Yang$^{1,4}$,
Chen Wang$^{1,3}$, and Guochun Liao$^{1}$%
\thanks{$^{1}$Robotic Assistant Inc., USA.}%
\thanks{$^{2}$Department of Electrical and Computer Engineering,
George Mason University, Fairfax, VA, USA.}%
\thanks{$^{3}$Department of Computer Science and Engineering,
University at Buffalo, Buffalo, NY, USA.}%
\thanks{$^{4}$School of Mechanical and Aerospace Engineering,
Nanyang Technological University, Singapore.}%
}

\begin{document}
\maketitle

\begin{abstract}
Long-horizon mobile manipulation requires coherent behavior across multi-step decisions, actions, outcomes, and environmental changes.
As execution unfolds, the information supporting an action can become outdated, action outcomes can diverge from intent, and unrecognized errors can persist into later decisions. Existing embodied-agent systems have made substantial progress in planning, skill execution, and feedback-driven replanning, yet a new decision can still be grounded in stale knowledge or an incorrect assumption about what prior execution actually achieved.
Reliable long-horizon autonomy depends not only on choosing good actions, but on repeatedly re-establishing both the evidence for what to do next and the physical conditions from which to do it.
We present \systemname{}, an embodied-agent framework that maintains and actively expands persistent world knowledge while keeping physical execution observable and recoverable. When information is missing or outdated, the robot can acquire new evidence through exploration and perception; when execution deviates from intent, it can detect the deviation, intervene, and recover before deciding what to do next. Together, these mechanisms ground each subsequent action in current evidence and the physical state that actually resulted from prior execution.
Experiments on physical and simulated mobile-manipulation tasks show that \systemname{} can sustain execution across search, repeated delivery, and articulated household interaction, illustrating how persistent spatial knowledge, current physical grounding, and closed-loop execution can be integrated within a single long-horizon mobile-manipulation framework. Controlled studies further show that retaining updated spatial evidence improves revisiting relocated objects, while execution-time feedback improves recovery from object loss during transport.
\end{abstract}

\section{Introduction}
\label{sec:intro}

Long-horizon mobile manipulation is difficult because each action can change the context on which the remaining plan depends. A robot asked to fetch and deliver an object may begin without knowing where the object is, discover it only after exploring several areas, arrive at a location where the object has since moved, or lose the object after an initially successful grasp. Each of these situations changes what the robot should believe and which subsequent actions remain meaningful. If such changes are not detected and reflected in subsequent reasoning, the robot can continue executing a plan whose assumptions are no longer valid, compounding the error over later actions.

\begin{figure}[tbp]
    \centering
    \includegraphics[width=0.47\textwidth]{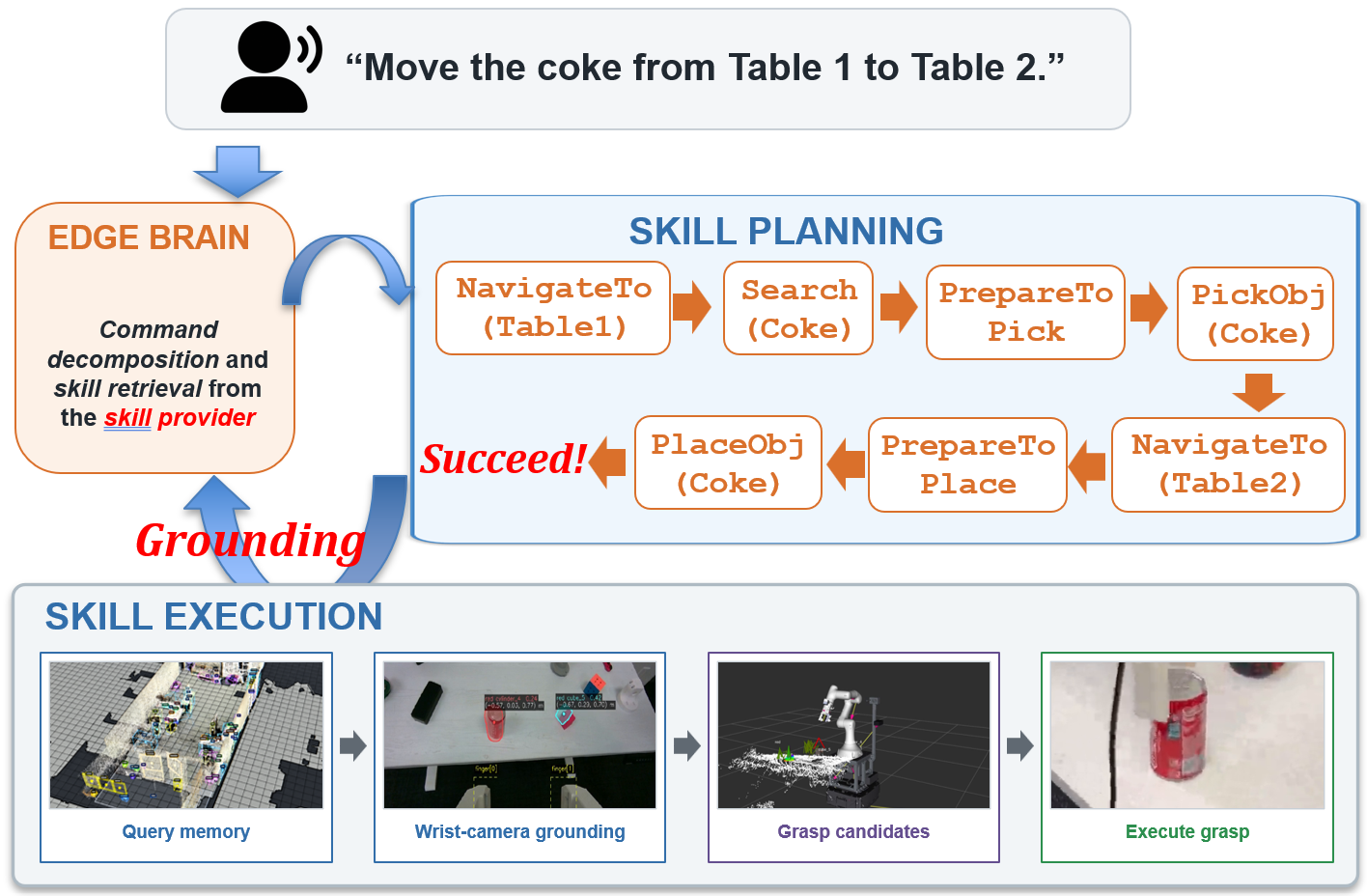}
    \caption{\textbf{Overview of the proposed grounded mobile-manipulation process.} The Edge Brain interprets a language command and selects one provider-executable skill at a time. During and after each skill execution, wrist-camera observations, sensor feedback, spatial memory, and execution outcomes provide updated evidence for continued execution or the next decision.}
    \label{fig:overview}
\end{figure}

Recent embodied-agent systems have substantially improved language-based planning, skill execution, and feedback-driven replanning~\cite{saycan2022,innermonologue2022,doremi2024,codeasmonitor2025}. Other systems extend these capabilities with large-scale spatial reasoning, persistent scene representations, and active exploration~\cite{sayplan2023,bumble2024,momallm2024,dovsg2024,epog2026}. These advances provide increasingly capable individual components, but a new decision can still be made from stale world knowledge or from an incorrect interpretation of what prior execution actually achieved.

We argue that reliable long-horizon autonomy requires repeatedly re-establishing both the evidence for what to do next and the physical conditions from which to do it. Figure~\ref{fig:overview} illustrates this process at a high level. We instantiate this principle in \systemname{}, an embodied-agent framework that maintains and actively expands persistent spatial knowledge while keeping physical execution observable and recoverable.
A persistent geometric-semantic map is maintained continuously by the perception stack, preserving spatial context across tasks while incorporating newly observed objects and changes to previously known ones. The LLM queries this maintained state when needed and can trigger exploration when required information is still unavailable. Persistent spatial knowledge guides search and navigation, while manipulation is grounded again in current local perception rather than directly relying on stored geometry.
During physical execution, the agent continues to receive visual and sensor feedback while a skill is running. Execution is evaluated against observed effects rather than controller completion alone, allowing the agent to detect deviations and interrupt an ongoing action before it finishes. The robot then performs physical recovery before the next decision, enabling subsequent reasoning to proceed from newly observed conditions rather than the state that was intended. Structured execution history and bounded recovery constrain repeated attempts when local correction does not succeed.
We organize these mechanisms around four principles: maintain state for its intended use, keep the agent informed while acting, verify effects rather than completion alone, and recover physically before continuing within explicit limits.

Our contributions are:
\begin{itemize}\setlength{\itemsep}{1pt}\setlength{\parskip}{0pt}
\item We formulate sustained mobile manipulation around a common source of long-horizon failure: the evidence or physical state supporting a subsequent action may no longer match the world as execution progresses.

\item We develop \systemname{}, an embodied-agent framework that couples persistent and actively acquired world knowledge with execution-time multimodal feedback, effect verification, physical intervention, and recovery, repeatedly grounding subsequent actions in current evidence and resulting physical state.

\item We evaluate \systemname{} across physical and simulated long-horizon tasks and use controlled state-change studies to isolate the effects of cross-request spatial memory and execution-time feedback.

\end{itemize}

\section{Related Work}
\label{sec:related}

\subsection{Planning, Exploration, and Mobile Manipulation}

SayCan~\cite{saycan2022} grounds language-based skill selection in robotic affordances, while Inner Monologue \cite{innermonologue2022} incorporates execution feedback into subsequent reasoning. SayPlan ~\cite{sayplan2023} scales planning through hierarchical scene graphs, and BUMBLE~\cite{bumble2024} extends vision-language reasoning and memory to building-wide mobile manipulation. Exploration has also been integrated into task reasoning: MoMa-LLM~\cite{momallm2024} dynamically constructs scene representations during interactive search, while EPoG~\cite{epog2026} jointly reasons over exploration and sequential manipulation. These works establish large-scale planning, exploration, and multi-step manipulation as important capabilities. \systemname{} focuses on maintaining their connection to physical execution and recovery as a task unfolds.

\subsection{Persistent Spatial Knowledge}

Persistent spatial representations allow embodied agents to reason beyond the current observation. ConceptGraphs~\cite{conceptgraphs2023} constructs open-vocabulary 3-D scene graphs for embodied reasoning, while DynaMem~\cite{dynamem2024} maintains online spatio-semantic memory, explores when queried objects are unknown, and updates the representation as the environment changes. DovSG~\cite{dovsg2024} similarly maintains dynamic geometric and semantic scene structure for long-term mobile manipulation. \systemname{} uses continuously maintained spatial memory as a source of current knowledge while grounding manipulation again in fresh local observations.

\subsection{Execution Monitoring and Failure Recovery}

Execution monitoring has increasingly been integrated with language-based robot agents. DoReMi~\cite{doremi2024} checks generated task constraints with a VLM during execution and replans when violations occur. Code-as-Monitor~\cite{codeasmonitor2025} uses generated visual programs for reactive and proactive constraint monitoring, while REFLECT~\cite{reflect2023} uses multisensory execution traces to diagnose failures and guide correction. More recent systems further explore execution-time intervention and verification over long-running tasks~\cite{omniact2026,baton2026}. \systemname{} connects such execution-time evidence to physical interruption and recovery, so subsequent decisions are made from the state actually reached by the robot.

\subsection{Execution Architectures and Long-Term Autonomy}

Reactive execution and cancellation have long been supported by behavior trees~\cite{colledanchise2018bt} and ROS actions~\cite{ros2actions2019}, while STRANDS~\cite{strands2017} demonstrates the importance of integrated system design for long-term robotic deployment. Recent embodied-agent runtimes further combine foundation-model reasoning with persistent state, verification, scheduling, and safety mechanisms~\cite{aeros2026,holoagent2026,phyagentos2026}. \systemname{} builds on these ideas with a specific focus on sustained mobile manipulation, coupling maintained spatial knowledge with execution-time observation, intervention, and physical recovery.

\section{Method}
\label{sec:system}

\begin{figure*}[t]
    \centering
    \includegraphics[width=0.97\textwidth]{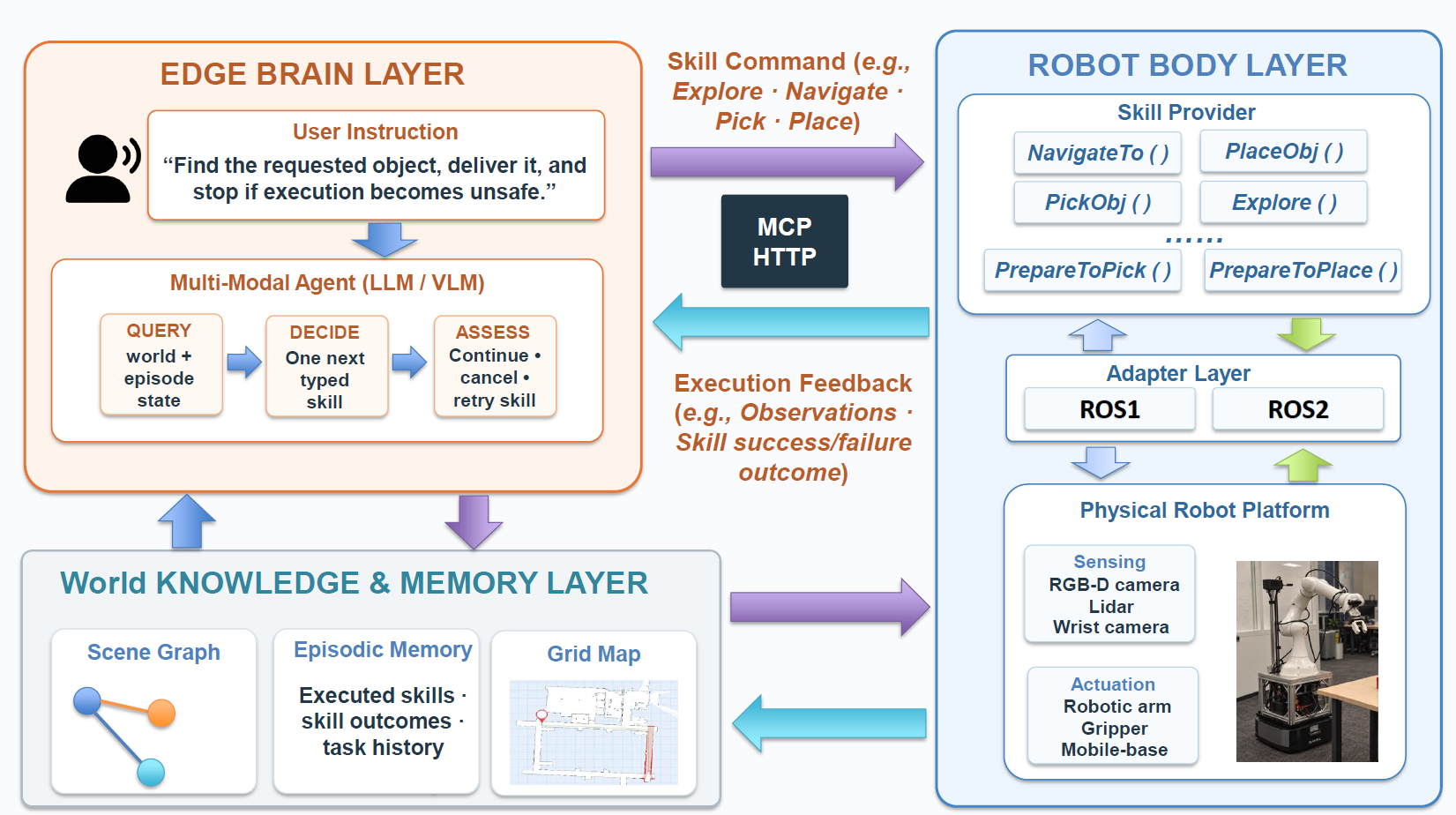}
    \caption{System architecture of \systemname{}. 
    The Edge Brain interprets the user instruction and follows a
    query--decide--assess loop, issuing one typed skill command at a time through MCP/HTTP. The Robot Body Layer exposes platform capabilities through a unified skill provider and translates skill calls through ROS1/ROS2 adapters into sensing and actuation on the mobile manipulator. Execution observations and skill outcomes are returned to the agent, closing the brain--body feedback loop. The World Knowledge and Memory Layer maintains the scene graph, grid map, and episodic execution history; it is updated from robot observations and queried by the agent to ground
    subsequent decisions.}
    \label{fig:system_architecture}
\end{figure*}

\subsection{Closed-Loop Execution Around Current Evidence}
\label{sec:overview}

\systemname{} follows a stepwise execution strategy: the robot commits only to the next physical action and then decides what to do based on the resulting observations and execution outcome. We use \emph{task} to denote a user objective, \emph{skill} to denote a robot capability exposed by the robot body layer, and \emph{action} to denote one invocation of a skill.

As shown in Fig.~\ref{fig:system_architecture}, the system consists of three main layers. The \emph{Edge Brain Layer} contains the multimodal agent, which interprets the user instruction, queries the current world and episode state, selects the next skill, and assesses whether execution should continue, be retried, or be terminated. The \emph{World Knowledge \& Memory Layer} maintains persistent task-relevant information, including the scene graph, episodic memory of executed skills and outcomes, and the grid map used for spatial reasoning and navigation. The \emph{Robot Body Layer} exposes executable robot skills through a skill provider and connects them to the physical robot through the ROS1/ROS2 adapter layer.

Execution proceeds in a closed loop. The Edge Brain issues one skill command at a time, such as \texttt{Explore}, \texttt{NavigateTo}, \texttt{PickObj}, or \texttt{PlaceObj}, through the MCP/HTTP interface. The Robot Body Layer executes the requested skill and returns execution feedback, including observations and the success or failure outcome. This feedback is then used to update the agent's current evidence and, when necessary, the world knowledge and episodic memory before the next skill is selected.

The agent may reason over a longer task sequence, but only the next selected skill is committed for execution. After each skill completes or fails, the system re-evaluates the current world state and execution history before proceeding. This prevents a multi-step plan from being treated as an unconditional execution queue and allows the robot to adapt when the environment, task state, or previous execution result differs from expectation.

\subsection{Maintaining and Acquiring Spatial Evidence}
\label{sec:state}

A persistent geometric-semantic scene graph is maintained continuously by the perception stack rather than by the language model. The representation combines geometric information with object-level semantic state and is updated as objects are newly observed, moved, removed, or re-identified. The agent queries this maintained state when spatial information is required, so later decisions can use the latest available estimate without requiring the LLM to preserve an evolving copy of the environment in its context.

Persistent memory does not imply that all information needed for a task is already available. If a requested target cannot be located from the current map, the agent can initiate exploration of unvisited regions and use the resulting observations to extend the maintained representation. Information gathering therefore becomes an admissible continuation of the task itself: a missing target leads to further observation rather than an invented location or premature failure. Newly acquired spatial knowledge remains available to subsequent actions and later requests.

Stored spatial knowledge is also used according to its precision. Map-level object information is sufficient to guide search and navigation, but is not treated as current contact geometry. After reaching the relevant workspace, manipulation re-detects and localizes the target using the wrist camera from the robot's current configuration. The same local grounding is repeated after an interruption or failed interaction. Persistent memory therefore answers primarily \emph{where to look or act}, while current perception establishes the evidence needed for precise physical interaction.

\subsection{Observing and Verifying Physical Execution}
\label{sec:observable}

Re-establishing evidence is also necessary after an action begins. A physical skill can remain active for substantially longer than a single agent inference, during which its outcome may diverge from the assumption under which it was selected. \systemname{} therefore keeps the observation path active while the skill executes. The harness periodically provides wrist-camera observations and relevant sensor states to the multimodal agent, allowing it to assess whether the ongoing execution remains consistent with the task.

This feedback is complementary to robot-local control. Navigation and manipulation controllers continue to react to low-level physical feedback, while the agent evaluates task-level evidence that may not be captured by controller termination conditions. For example, a navigation controller may still be executing normally after an object has been lost during transport. Such observations can cause the agent to allow execution to continue or to request interruption before the active skill would otherwise return.

Normal completion is likewise not treated as sufficient evidence of success. Skill outcomes are verified against observed effects using provider-specific sensor checks together with multimodal assessment. A completed gripper motion, for example, does not by itself establish that an object was successfully acquired or remained held. Execution-time assessment therefore asks whether an active action should continue, while completion-time verification asks what state the action actually produced.

Each completed or interrupted action returns a structured result containing
\texttt{success}, \texttt{failure\_kind}, \texttt{narration}, and supporting
\texttt{observations}. The narration records observed state rather than intended effects, and success is not asserted when the available evidence is insufficient to establish it. These results become evidence for the next agent decision rather than merely status codes from the underlying controller.

\subsection{Interrupting, Recovering, and Re-grounding}
\label{sec:recovery}

Detecting a deviation is useful only if the robot can establish conditions from which another meaningful action can be taken. When execution-time evidence indicates that the active skill should no longer continue, the agent can invoke \texttt{cancel}. Cancellation has physical semantics: the robot stops the affected task-directed motion and performs an action-specific recovery procedure before control returns for next-action selection.

For mobile manipulation, recovery may return the arm to a configuration from which the workspace can be observed again. The next decision can then use a fresh wrist observation together with the maintained spatial map and the recorded execution outcome. Thus, recovery does not restore the world to the state that was intended, nor does it roll back changes caused by the failed action. Instead, it creates a useful physical condition from which the resulting state can be observed and reasoning can resume.

This produces a repeated execution cycle:
\emph{act, observe, verify, recover when necessary, and decide again}.
If a grasp fails, for example, the subsequent decision is not conditioned on the assumption that the object is held. If an object is lost during transport, the current motion can be stopped, the arm recovered for observation, and the target localized again before another manipulation attempt. In this way, the state produced by execution---rather than the state predicted by the original plan---becomes the basis for subsequent action. Algorithm~\ref{alg:execution} summarizes this evidence-grounded execution cycle.

\begin{algorithm}[t]
\caption{Evidence-grounded execution in \systemname{}}
\label{alg:execution}
\footnotesize
\begin{algorithmic}[1]
\Require Goal $g$, spatial memory $M$, execution history $H$
\While{the task is active and continuation is permitted}
\State Agent queries $M$ and $H$ as needed
\State Agent selects the next action $a$
\If{$a$ requires unavailable information}
\State Acquire evidence through observation or exploration
\State \textbf{continue}
\EndIf
\State Validate and launch $a$
\While{$a$ is active}
\State Receive execution-time images and sensor feedback
\State Agent assesses whether $a$ should continue
\If{interruption is requested}
\State Stop task-directed motion and perform physical recovery
\State \textbf{break}
\EndIf
\EndWhile
\State Verify the state actually produced by $a$
\State Record observations and outcome in $H$
\State Update runtime limits
\EndWhile
\State \Return verified completion or assistance request
\end{algorithmic}
\end{algorithm}

\subsection{Runtime State and Bounded Continuation}
\label{sec:runtime}

The evidence available to the agent is complemented by structured runtime state that does not depend on the language model remembering previous failures. The harness records executed actions, outcomes, failure classes, and recovery attempts, and enforces configured duration and retry limits. Repeated failure therefore cannot generate an unconstrained sequence of replanning attempts: once continuation is no longer permitted, the task terminates with an \texttt{ASSISTANCE\_REQUIRED} outcome and the recorded execution history.

Capabilities are exposed to the agent through a common interface that specifies their arguments, outcome semantics, duration and retry policies, and cancellation support. The harness validates an invocation before dispatch and distinguishes malformed or unavailable calls from failures of the physical action itself. Recovery actions pass through the same execution interface rather than bypassing runtime checks. Safety-critical outcomes and robot-level protective stopping remain independent of discretionary agent recovery and are not converted into ordinary retries.

Navigation, perception, and manipulation providers communicate with the asynchronous harness through MCP/HTTP interfaces. The deployed robot stack supplies geometric mapping, tracking and re-identification based semantic mapping, base and arm control, gripper sensing, and wrist perception. The framework is designed to operate above these mapping, perception, and control components, coordinating them through a common evidence-grounded execution loop.

\section{Experiments}
\label{sec:experiments}

We evaluate whether \systemname{} sustains mobile manipulation across known, missing, and increasingly dependent task contexts. Tasks~1--4 measure end-to-end task completion on the physical and simulated platforms, while stage-level logs and execution traces provide diagnostic evidence about where task progress succeeds or breaks down. We further conduct two controlled state-change studies to isolate the roles of persistent spatial knowledge and execution-time feedback.

\subsection{Experimental Setup}
\label{sec:exp_setup}

\begin{figure}[t]
    \centering
    \includegraphics[width=\linewidth]{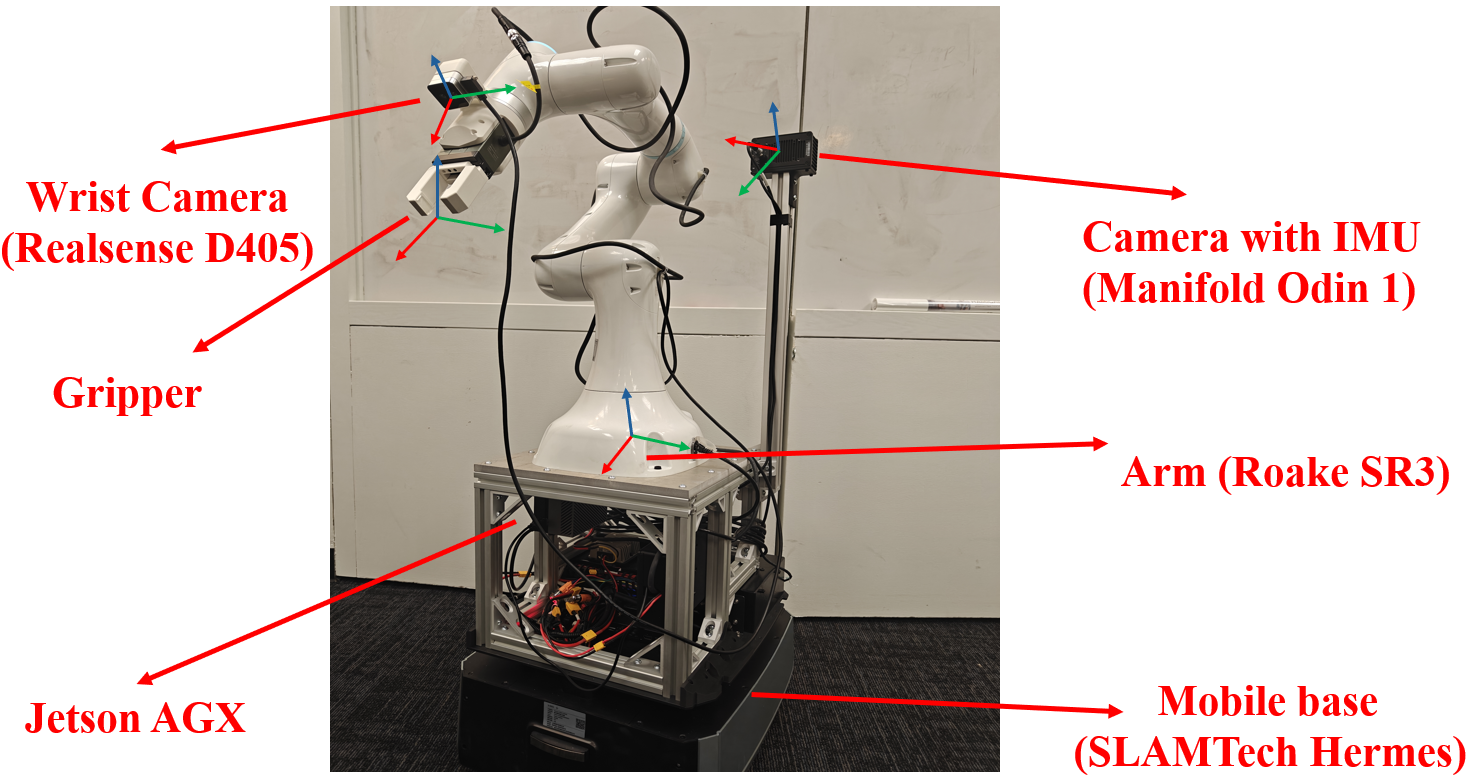}
    \caption{Physical mobile manipulator. Base-mounted sensing maintains spatial context; wrist perception supplies current manipulation geometry.}
    \label{fig:rob}
\end{figure}

\paragraph{Platforms}
The physical robot combines a SLAMTEC Hermes base \cite{slamte}, a ROKAE SR3 six-degree-of-freedom arm \cite{rokae}, and a customized gripper (Fig.~\ref{fig:rob}). An RPLIDAR S2 \cite{RPLIDAR_S2} supports localization and grid-map navigation. A base-mounted Manifold Odin 1 camera--IMU unit \cite{odin1} provides RGB-D and inertial observations for the semantic scene graph, aligned with the navigation map. A RealSense D405 wrist camera provides local manipulation observations, while a Jetson AGX Orin supports semantic perception and high-level execution. The MuJoCo kitchen~\cite{todorov2012mujoco} reproduces the robot's kinematics, joint limits, and skill interfaces and includes an articulated refrigerator. Tasks~1--3 run on hardware; Task~4 runs in simulation. Their results are reported separately.

\paragraph{Implementation settings}
The high-level multimodal agent uses Qwen2.5-VL 7B~\cite{Qwen2.5-VL}. Geometric mapping and semantic perception run continuously at 10~Hz and 5~Hz, respectively, while execution-time multimodal assessment is performed at 0.5~Hz. During an active skill, the agent receives the current wrist-camera observation together with relevant sensor and execution state; persistent spatial information is queried on demand rather than repeatedly inserted into the agent context. All tasks use the same skill interfaces, prompting scheme, and runtime policies. Local execution is bounded after three consecutive failures, and each subtask has a five-minute execution limit.

\paragraph{Tasks}
\textbf{Task 1 Known-Object Delivery} uses a remembered target location for navigation, followed by wrist-based re-localization, pickup, transport, and placement. It exercises the transition from persistent knowledge to current physical grounding.
\textbf{Task 2 Unknown-Object Search and Delivery} starts without the target location. The agent searches candidate workspaces, records discoveries in spatial memory, and re-localizes the target for manipulation. When necessary, it repositions the base and repeats grounding. This tests whether acquired information supports a completed interaction, not only target discovery.
\textbf{Task 3 Multi-Object Delivery} consists of 5--8 sequential object deliveries across multiple workspaces without resetting the robot or spatial memory between requests. Later requests can reuse earlier observations, requiring the system to carry task-relevant spatial context across the full sequence.
\textbf{Task 4 Household Manipulation} retrieves a carton from a refrigerator and delivers it to the island, then delivers a cup from another workspace without resetting the simulation. It extends the same framework to articulated interaction and dependent deliveries. Targets are physically feasible for the robot, although its initial base pose may not permit a grasp.

\paragraph{Measures}
Task Success Rate (TSR) requires the specified final object states to be physically verified. Stage Success Rate (SSR) is the fraction of trials that successfully complete a stage among those that reach it, while Step Reach Rate (SRR) reports the fraction of all trials reaching it. Retries and exploratory actions do not count as completed tasks. Trial-level scoring is independent of the agent's completion declaration; assistance, exhausted limits, or a false completion declaration ends autonomous evaluation.

\subsection{Task Performance and Physical Grounding}
\label{sec:results}

\begin{figure*}[t]
    \centering
    \includegraphics[width=\textwidth]{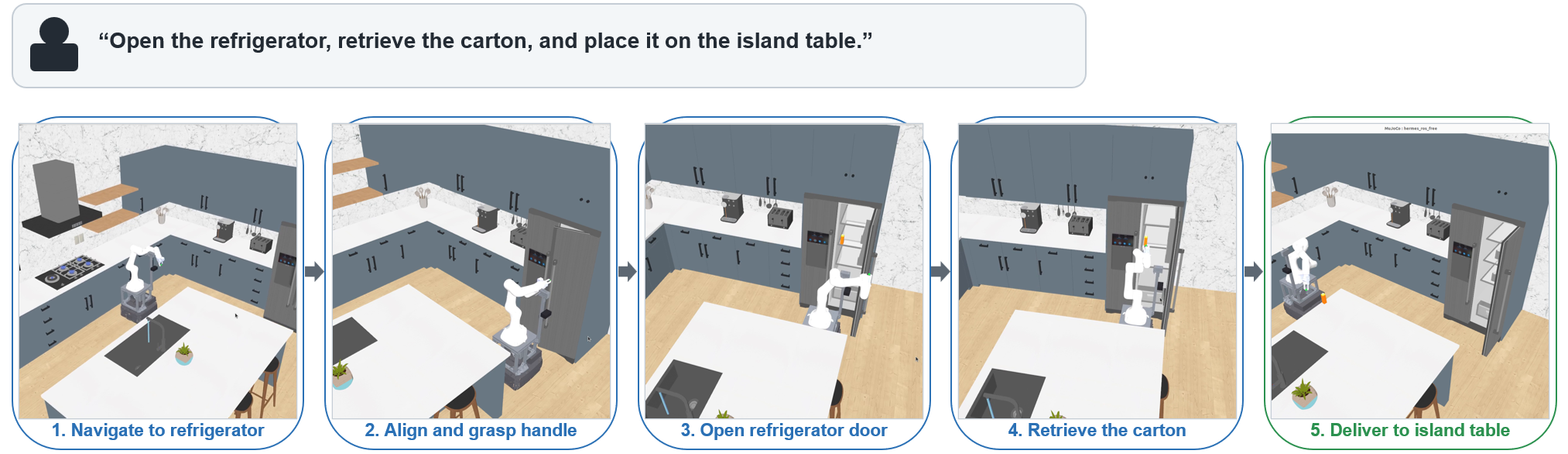}
    \caption{Refrigerator retrieval in Task~4: approach, handle interaction, door opening, carton pickup, and delivery to the island. The full task also includes a subsequent cup delivery.}
    \label{fig:t4}
\end{figure*}

Table~\ref{tab:overall_results} reports eight successful Task~1 trials, seven of eight Task~2 trials, and six of eight Task~3 trials. These results cover memory-guided interaction, discovery followed by delivery, and repeated operations with retained spatial state. Task~4 extends the demonstrated skill sequence in simulation (Fig.~\ref{fig:t4}). The four tasks probe complementary forms of increasing execution complexity rather than a single calibrated difficulty scale.

\begin{figure*}[t]
    \centering
    \includegraphics[width=\textwidth]{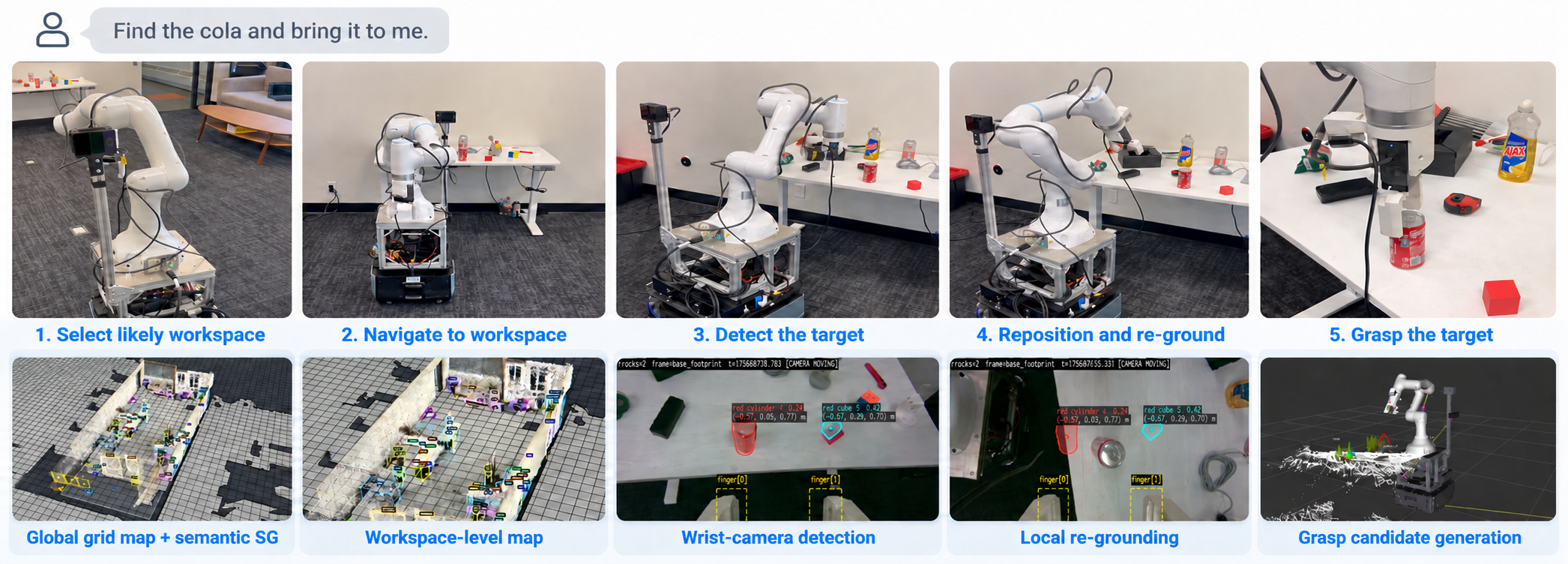}
    \caption{Task~2: workspace search produces a target location for navigation, followed by wrist re-localization and manipulation. An insufficient base pose triggers repositioning and renewed grounding. The rows show physical execution and the associated spatial and local-perception evidence.}
    \label{fig:task2}
\end{figure*}

\begin{figure}[t]
    \centering
    \includegraphics[width=\linewidth]{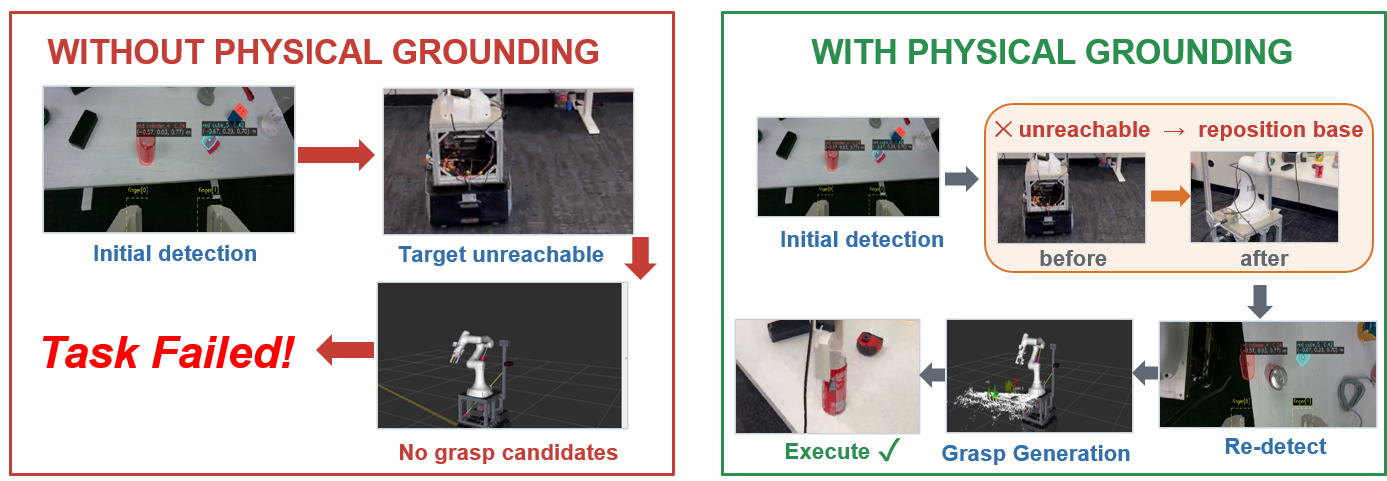}
    \caption{Representative reachability correction in Task~1. A visible target is initially unreachable; repositioning and renewed wrist observation permit a feasible grasp.}
    \label{fig:grounding_correction}
\end{figure}

\begin{table}[t]
    \centering
    \caption{End-to-end task performance across the physical and simulated evaluations.}
    \label{tab:overall_results}
    \footnotesize
    \setlength{\tabcolsep}{4pt}
    \begin{tabular}{@{}llrrr@{}}
        \toprule
        Task & Platform & Trials & Successful & TSR (\%) \\
        \midrule
        Task 1 & Physical   & 8 & 8 & 100.0 \\
        Task 2 & Physical   & 8 & 7 & 87.5  \\
        Task 3 & Physical   & 8 & 6 & 75.0  \\
        Task 4 & Simulation & 8 & 6 & 75.0  \\
        \bottomrule
    \end{tabular}
\end{table}
Table~\ref{tab:skill_results} identifies where the reported Task~1--2 trials cease to progress. Search succeeds in seven Task~2 trials, and all seven complete the listed downstream stages. Thus, this cohort's unsuccessful trial is localized to search rather than subsequent manipulation. SSR measures success among trials that reach a stage, while SRR exposes failures that prevent later stages from being attempted. The Task~2 sequence connects discovery, spatial memory, and wrist-based grounding (Fig.~\ref{fig:task2}). Together with Task~1, it illustrates the distinction between persistent evidence that identifies where to act and current local evidence that determines whether interaction is physically actionable. The Task~1 example in Fig.~\ref{fig:grounding_correction} shows the complementary physical requirement: a visible target may still be unreachable from the current configuration, requiring base correction, renewed observation, and grasp regeneration before manipulation can proceed.

\begin{table}[t]
    \centering
    \caption{Reported physical stage-level performance. SSR excludes unreached stages; SRR retains all trials in its denominator.}
    \label{tab:skill_results}
    \footnotesize
    \setlength{\tabcolsep}{3pt}
    \begin{tabular}{@{}llrrr@{}}
        \toprule
        Task & Skill Step & Reached Trials & SSR (\%) & SRR (\%) \\
        \midrule
        T1 & Navigation    & 8 & 100.0 & 100.0 \\
        T1 & Re-grounding  & 8 & 100.0 & 100.0 \\
        T1 & Grasping      & 8 & 100.0 & 100.0 \\
        T1 & Placement     & 8 & 100.0 & 100.0 \\
        \midrule
        T2 & Search        & 8 & 87.5  & 100.0 \\
        T2 & Navigation    & 7 & 100.0 & 87.5  \\
        T2 & Re-grounding  & 7 & 100.0 & 87.5  \\
        T2 & Grasping      & 7 & 100.0 & 87.5  \\
        T2 & Placement     & 7 & 100.0 & 87.5  \\
        \bottomrule
    \end{tabular}
\end{table}

\subsection{Sustained Multi-Step Execution and Natural Failure Modes}
\label{sec:exp_long_horizon}

\paragraph{Sustained execution}
Task~3 provides the main physical evaluation of sustained execution. Each trial consists of 5--8 sequential object deliveries across multiple workspaces, without resetting the robot or its spatial memory between requests. Successful Task~3 trials last approximately 15 minutes on average.
Six of eight trials complete the full task (Table~\ref{tab:overall_results}). Unlike Tasks~1--2, success therefore requires the system to preserve useful task context across repeated navigation and manipulation rather than completing a single delivery in isolation. These results show that the integrated system can sustain multi-step mobile manipulation across repeated deliveries while preserving spatial state across requests.

Task~4 evaluates a different form of task complexity in simulation. The robot approaches and opens a refrigerator, retrieves a carton, delivers it to the island, and then completes a second delivery from another workspace without resetting the simulation (Fig.~\ref{fig:t4}). Six of eight trials complete the full task. This extends the demonstrated execution sequence to articulated interaction and dependent household manipulation. Since Task~4 is simulated whereas Task~3 is executed on hardware, their success rates are reported as separate demonstrations rather than as a direct comparison of difficulty.

\paragraph{Observed failure modes}
\begin{figure}[ht]
    \centering
    \includegraphics[width=0.23\textwidth]{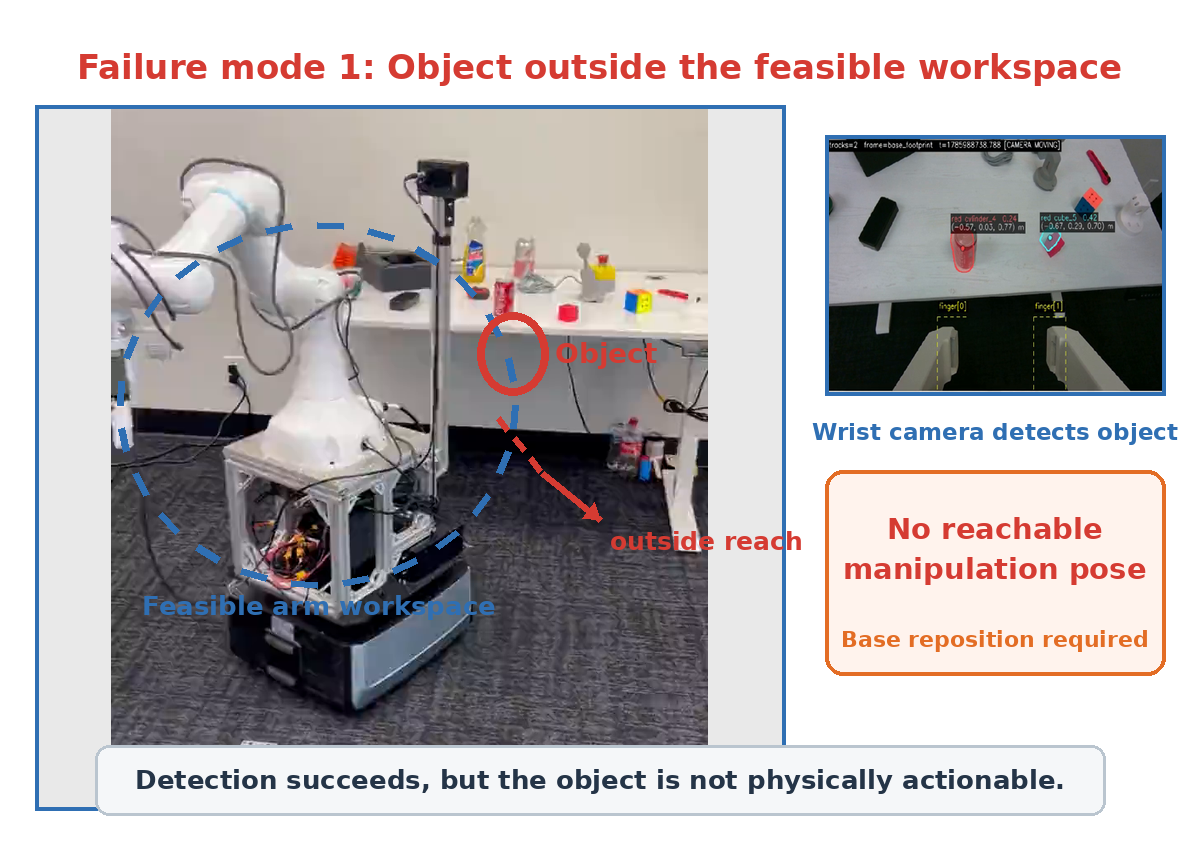}
    \hfill
    \includegraphics[width=0.23\textwidth]{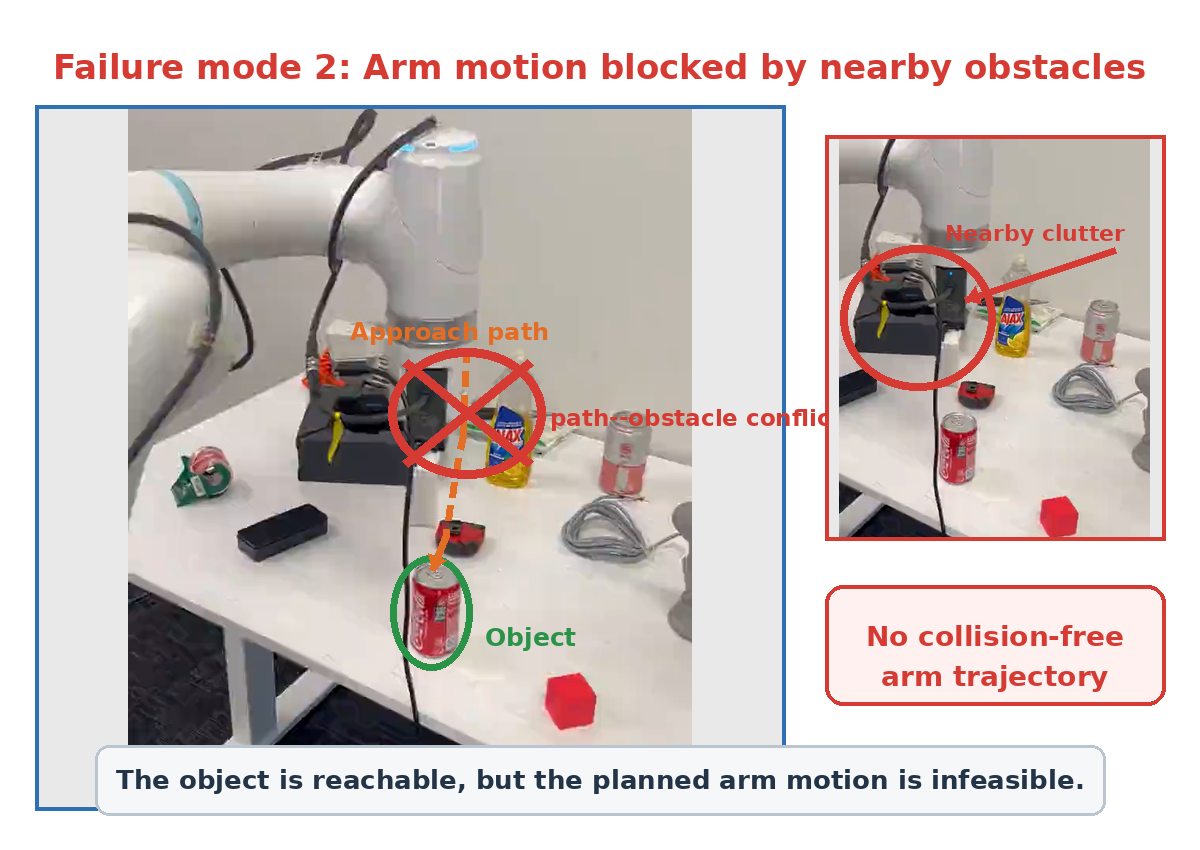}
    \caption{\textbf{Representative skill-execution failures.}
    The object may be detected but remain outside the manipulator's feasible
    workspace from the current base pose (left), or it may be reachable while
    nearby obstacles prevent a collision-free arm motion (right).}
    \label{fig:skill_failure_modes}
\end{figure}

Figure~\ref{fig:skill_failure_modes} shows representative failures from the execution logs in which the high-level plan remains plausible but the required physical interaction cannot be completed. A target may be visible yet unreachable from the current base pose, causing \texttt{PrepareToPick} to request base correction through \texttt{BASE\_REPOSITION\_REQUIRED}. Repositioning can exhaust its allowed attempts, and even after the target becomes reachable, the arm may still fail to find a collision-free approach or retreat trajectory. These cases illustrate why sustained task execution depends on repeatedly grounding high-level intent in the robot's current physical configuration rather than treating a semantically valid plan as sufficient for execution.

Together, Tasks~1--4 characterize the integrated system across local grounding, active search, repeated physical delivery, and articulated household manipulation.

\subsection{Controlled State-Change Evaluation}
\label{sec:controlled_state_change}

We conduct two controlled studies to isolate how \systemname{} handles two complementary forms of state invalidation: outdated spatial knowledge across requests and physical-state changes during active execution. Each configuration is evaluated over eight matched trials under the same task limits.

\paragraph{Object relocation}
The robot first observes a target object, which is then moved to another workspace before a later request. Both configurations receive the same opportunity to observe the object's new location before the revisit request begins; the relocation itself is not explicitly communicated to the agent. The controlled difference is whether the resulting object-location evidence is retained across the request boundary.

We compare full \systemname{} with a \emph{request-local memory} variant. Both use the same perception, exploration, navigation, wrist grounding, manipulation, and verification components, but the request-local variant discards object-location information acquired in previous requests.

We report \emph{Revisit Localization Rate}, which requires the relocated target's current position to be correctly established within the task limits, and \emph{Delivery Success Rate}, which additionally requires the target to be grasped and delivered to the requested destination.

\begin{table}[t]
    \centering
    \caption{Controlled object-relocation study over eight trials per configuration.}
    \label{tab:relocation_ablation}
    \footnotesize
    \setlength{\tabcolsep}{6pt}
    \begin{tabular}{@{}lcc@{}}
        \toprule
        Configuration & Revisit Loc. & Delivery Success \\
        \midrule
        Request-local memory & 2/8 & 2/8 \\
        Full \systemname{}    & 7/8 & 6/8 \\
        \bottomrule
    \end{tabular}
\end{table}

Table~\ref{tab:relocation_ablation} shows that retaining updated spatial evidence substantially improves both re-localization and downstream task completion. Full \systemname{} establishes the target's current location in 7/8 trials, compared with 2/8 under request-local memory, and completes 6/8 versus 2/8 deliveries. Because both configurations receive the same opportunity to observe the relocated target and share the same downstream components, the localization gap reflects whether updated spatial evidence remains available to the later request. The one additional delivery failure under full \systemname{} further separates successful re-localization from downstream physical execution.

\paragraph{Object loss during transport}
The second study evaluates whether execution-time feedback changes recovery when the physical state assumed by an ongoing skill becomes invalid. Each trial begins with a successful grasp. Immediately after transport starts, the experimenter removes the object from the gripper and places it back on the source table. The transport controller remains otherwise executable, so the disturbance does not itself force the active skill to terminate.

We compare full \systemname{} with a \emph{boundary-feedback} variant. Both configurations use the same robot controllers, wrist perception, post-action verification, recovery behaviors, and task limits. The difference is that full \systemname{} continues to expose multimodal observations to the agent while transport is active, whereas the boundary-feedback variant provides high-level observations only after the skill terminates.

We report \emph{In-Execution Detection Rate}, requiring the object loss to be recognized before transport terminates, and \emph{Recovery Success Rate}, requiring the robot to autonomously re-establish the object's state and complete the original delivery within the task limits.

\begin{table}[t]
    \centering
    \caption{Controlled object-loss study over eight trials per configuration.}
    \label{tab:object_loss_ablation}
    \footnotesize
    \setlength{\tabcolsep}{6pt}
    \begin{tabular}{@{}lcc@{}}
        \toprule
        Configuration & In-Exec. Detection & Recovery Success \\
        \midrule
        Boundary feedback & 0/8 & 3/8 \\
        Full \systemname{} & 8/8 & 7/8 \\
        \bottomrule
    \end{tabular}
\end{table}

Table~\ref{tab:object_loss_ablation} shows that, as expected from the feedback
boundary, only full \systemname{} detects the injected object loss before
transport terminates.
More importantly, this earlier intervention translates into 7/8 successful recoveries, compared with 3/8 under boundary feedback. When the loss is detected during transport, the robot can interrupt the motion and re-ground while it is still near the source workspace. When detection is delayed until the skill boundary, the robot may already be far from the object and recovery requires broader re-exploration and re-navigation. The nonzero 3/8 recovery rate under boundary feedback shows that post-action verification and replanning can still recover some failures, while the 7/8 result for full \systemname{} indicates that making the deviation actionable earlier substantially improves recovery under the same task limits.

Together, the two studies isolate complementary benefits of the framework: retaining updated spatial evidence across requests improves revisiting moved targets, while execution-time feedback enables intervention before the robot moves far from the context in which a physical failure occurred.

\section{Conclusion}
\label{sec:conclusion}

We presented \systemname{}, an embodied-agent framework for sustained mobile manipulation under incomplete spatial knowledge and uncertain physical execution. The framework combines persistent spatial memory and active information acquisition with execution-time multimodal feedback, effect verification, and physical recovery, so subsequent actions are grounded in current evidence rather than assumed outcomes. Experiments across physical and simulated tasks demonstrate sustained execution over search, repeated delivery, and articulated manipulation, while controlled state-change studies show that persistent spatial knowledge improves revisiting relocated objects and execution-time feedback improves recovery from object loss during active transport. These results support the view that reliable long-horizon autonomy requires not only selecting appropriate actions, but also maintaining and re-establishing the evidence and physical conditions needed to continue.

\bibliographystyle{IEEEtran}
\bibliography{references}

\end{document}